\documentclass[letterpaper,10pt,conference]{ieeeconf}
\IEEEoverridecommandlockouts
\usepackage[T1]{fontenc}
\usepackage{amsmath,amssymb,graphicx,booktabs,cite,url}
\usepackage[hidelinks,pdfauthor={},pdftitle={CLARiM: Closed-Loop Active Perception for Relational Grounding in Mobile Manipulation}]{hyperref}

\usepackage{array,tabularx}
\usepackage{xcolor}
\usepackage[normalem]{ulem}

\title{CLARiM: Closed-Loop Active Perception for Relational Grounding in Mobile Manipulation}
\newif\ifreviewcopy
\reviewcopyfalse
\ifreviewcopy
  \author{\strut}
\else
\author{%
  Wenhui~Hu$^{1,2,*}$, Duoyao~Xu$^{1,*}$,
  Xinhao~Jiang$^{1}$, Chenyue~Zhou$^{3}$, Zhijie~Yan$^{4}$,\\
  Xiyu~Wang$^{1}$, Zhiyuan~Liu$^{5,6}$,
  Qiu~Shen$^{1}$, Xiaoxiao~Long$^{1,\dagger}$,
  Zihao~Zhang$^{2,\dagger}$%
  \thanks{$^{*}$Equal contribution.}%
  \thanks{$^{1}$Nanjing University, Nanjing, China.}%
  \thanks{$^{2}$Jiangsu Key Laboratory of AI for Industries,
    Institute of AI for Industries, Chinese Academy of Sciences,
    Nanjing, China.}%
  \thanks{$^{3}$Nanjing University of Aeronautics and
    Astronautics, Nanjing, China.}%
  \thanks{$^{4}$The Chinese University of Hong Kong,
    Shenzhen, China.}%
  \thanks{$^{5}$Beijing Institute of Technology, Beijing, China.}%
  \thanks{$^{6}$Zhongguancun Academy, Beijing, China.}%
  \thanks{$^{\dagger}$Corresponding authors: Xiaoxiao Long
    (\texttt{xxlong@nju.edu.cn}) and Zihao Zhang
    (\texttt{zhzhang@iaii.ac.cn}).}%
}
\fi
\begin{document}
\bstctlcite{ralbst}
\maketitle
\begin{abstract}
In cluttered environments frequently altered by human activity, mobile manipulators must distinguish visually similar objects using spatial relations expressed in natural language. Existing methods often struggle with target localization due to incomplete observations, limited spatial reasoning, and inadequate verification and error correction. We present \textbf{\emph{CLARiM}}, a mobile manipulation system integrating spatial reasoning, active perception and closed-loop feedback. The agent uses the spatial relations in the instruction to select candidate targets and reference objects. A task-driven next-best-view planner constructs a joint region of interest (ROI) from their point clouds. A geometric heuristic uses point cloud projections to rank candidate views by coverage, projected scale and motion cost. The planner computes the end-effector pose from the selected view frustum to bring candidate targets and reference objects into the same view. To resolve ROI ambiguity after spatial relation verification fails, the agent uses the updated local scene graph and failure history to revise its selection, rebuild the ROI and replan the next view. CLARiM identifies the intended object more accurately than DovSG in both real-world and simulated environments. It achieves task success rates of 69.15\% and 56.3\%, outperforming DovSG by 27.66 and 40.3 percentage points, respectively. The project page is available at \url{https://nju3dv-humanoidgroup.github.io/CLARiM}.
\end{abstract}

\section{Introduction}
\label{sec:intro}
Mobile manipulators must interpret natural language instructions, navigate to the relevant workspace, and pick and place the specified object~\cite{yenamandra2023homerobot,liu2024ok}. SayCan~\cite{brohan2023can} plans long-horizon tasks by combining language model predictions with skill feasibility estimates. In cluttered scenes frequently rearranged by people, category and appearance may not distinguish visually similar instances. Identifying the target then requires instance-level reasoning about spatial relations such as direction, distance, and order.

\begin{figure}[!b]
\centering
\includegraphics[width=\linewidth]{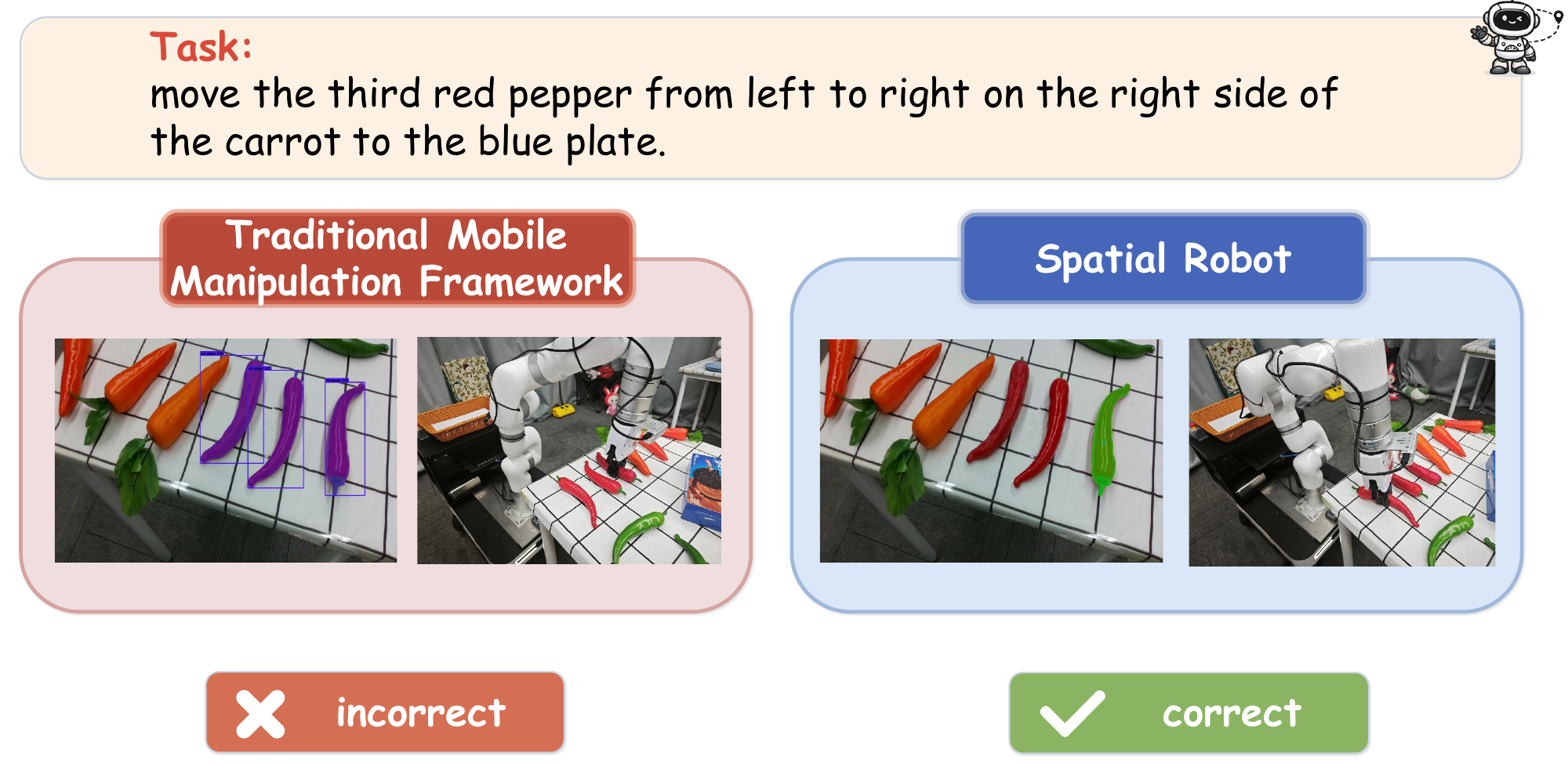}
\caption{Physical trial with preset wrist views. Both pipelines detect peppers, but only the pipeline on the right selects the third red pepper to the right of the carrot.}
\label{fig:motivation}
\end{figure}

Fig.~\ref{fig:motivation} illustrates the instruction \emph{``Count the red peppers to the right of the carrot from left to right and move the third one to the blue plate.''} Even with a feasible grasp for each pepper, the robot must still locate the carrot and order the peppers to its right. A closer wrist view helps with grasp planning but may exclude the carrot and intervening peppers, which are essential to identifying the target even though the gripper never touches them.

Open-vocabulary 3D scene graphs such as ConceptGraphs~\cite{gu2024conceptgraphs} and HOV-SG~\cite{werby2024hierarchical} support object retrieval and language-guided navigation. DovSG~\cite{yan2025dynamic} updates the graph as objects move, enabling adaptation during long-horizon tasks. ScanRefer~\cite{chen2020scanrefer} localizes objects in 3D scans from natural language descriptions, while RoboRefer~\cite{zhou2026roborefer} resolves complex spatial references in RGB or RGB-D images. Both can assess only spatial relations supported by their observations. Even at the correct workspace, a required reference object or candidate may be out of view.

Active perception can recover missing visual evidence. Some next-best-view (NBV) planners estimate information gain from occupancy probability fields~\cite{yan2023active}. Given a target's 3D bounding box, ActiveGrasp~\cite{breyer2022closed} acquires additional views to improve grasp quality. VISO-Grasp~\cite{shi2025viso} and RoboRetriever~\cite{wang2026roboretriever} combine spatial reasoning and active perception to retrieve occluded objects. I-Perceive~\cite{huang2026perceive} predicts a camera pose from the instruction and visual context. For 3D visual grounding, Geng~\cite{geng20263d} selects informative views, verifies local candidates, and revisits previously identified anchors when evidence conflicts.

Before identifying the grasp target, mobile manipulators must decide which objects to frame together. Multiple groups may satisfy the category and count constraints, making region of interest (ROI) selection ambiguous. A wrist view may show a carrot and three red peppers, yet only two may lie to its right. The robot must then revise the group, plan a new wrist pose, and verify the spatial relation before grasping.

We present \textbf{\emph{CLARiM}}, which integrates spatial reasoning, active perception, and closed-loop feedback for mobile manipulation. As shown in Fig.~\ref{fig:framework}, the agent selects candidate targets and reference objects from the local scene graph based on the instruction. The planner then uses their combined point clouds to determine a wrist pose that brings them into the same view. If the observed spatial relation does not match the instruction, the agent revises its selection and replans the view before grasping.

Our main contributions are as follows.

\begin{enumerate}
    \item \textit{Spatial reasoning for complex instructions.}
    We integrate spatial grounding into task planning. The agent parses object categories, count constraints, and spatial relations to select instances to observe together, then localizes the intended instance in the acquired image for grasp planning.

    \item \textit{Task-driven next-best-view planning.}
    Our planner ranks candidate views by joint ROI coverage, projected scale, and motion cost. It derives the end-effector observation pose from the selected camera frustum and hand--eye calibration without constructing a probabilistic field or estimating information gain along rays.

    \item \textit{Closed-loop feedback guided by a local scene graph.}
    The graph preserves instance identities across views. If verification fails, the agent uses the updated graph and recorded failure reasons to backtrack through its spatial reasoning, revise the reference objects and candidate targets, rebuild the ROI and replan the view.
\end{enumerate}

\section{Related Work}
\label{sec:related}

\subsection{Scene Memory for Mobile Manipulation}

Language-aligned 3D representations support open-vocabulary queries across views~\cite{kerr2023lerf,peng2023openscene,qin2024langsplat}. Hydra~\cite{hughes2022hydra} incrementally builds hierarchical 3D scene graphs. ConceptGraphs~\cite{gu2024conceptgraphs} matches objects across views, while HOV-SG~\cite{werby2024hierarchical} organizes objects by room and floor for navigation. DovSG~\cite{yan2025dynamic} updates graph regions affected by object motion. DynaMem~\cite{liu2025dynamem} updates a spatio-semantic point cloud as objects appear, disappear, or move. RoboEXP~\cite{jiang2024roboexp} infers object relations through physical interaction. Even in static scenes, new views can reveal a misidentified reference object. CLARiM links each failed verification to persistent instance IDs in a local scene graph so that the agent can reconsider its choice.

\subsection{Spatial Reasoning and Visual Grounding}

ScanRefer~\cite{chen2020scanrefer} grounds descriptions in 3D scans. MiKASA~\cite{chang2024mikasa} distinguishes similar instances using spatial relations to multiple anchors. RoboRefer~\cite{zhou2026roborefer} combines depth cues and multi-step reasoning to resolve spatial references. Incomplete views can omit objects needed to determine a target's ordinal position.

Geng~\cite{geng20263d} predicts informative views, verifies local candidates, revisits anchors when evidence conflicts, and retrieves the verified target's 3D geometry from scene memory. Before identifying the grasp target, CLARiM uses category, count, and spatial constraints to select instances for one wrist view. Their combined point clouds define the ROI.

\begin{figure}[!t]
\centering
\includegraphics[width=\linewidth]{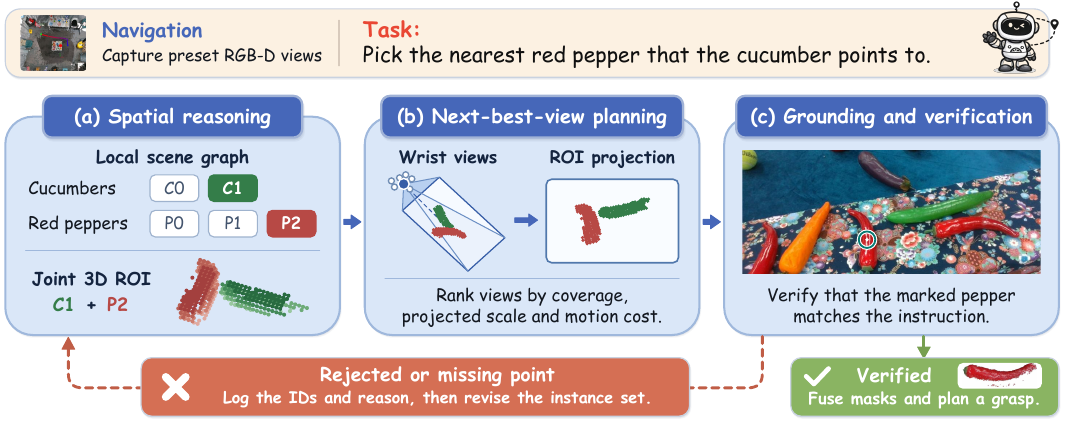}
\caption{Spatial pickup after navigation. (a) The agent selects a reference object and candidate targets to view together. (b) The planner selects a camera pose by projecting their joint point cloud into candidate wrist views. (c) The agent checks the marked object in the acquired image against the instruction. If verification fails, it revises the instance set and replans the view.}
\label{fig:framework}
\end{figure}
\subsection{Active Perception for Robotic Manipulation}

Early NBV planners used partial octrees~\cite{connolly1985determination}. Recent methods estimate information gain from scene uncertainty~\cite{yan2023active}. UNITE-NBV~\cite{jiang2026unite} combines uncertainty-guided sampling with learned gain prediction. Geometric methods derive feasible poses from imaging constraints~\cite{magana2023viewpoint} or assess visibility via occlusion, target scale, and completeness~\cite{hu2026oa}. ActiveGrasp~\cite{breyer2022closed} guides exploration with a given target bounding box. ActPerMoMa~\cite{jauhri2024active} balances information gain and grasp reachability in path selection. MOPS-PRM~\cite{meng2026sampling} incorporates multi-object monitoring costs into motion planning using scene graphs.

Among language-guided methods, VISO-Grasp~\cite{shi2025viso} exploits target--occluder relations, while RoboRetriever~\cite{wang2026roboretriever} aims the wrist camera at an object selected by a high-level planner. BeyondCSe~\cite{lee2026beyond} uses interaction history and scene geometry to find views that may reveal occluded targets. I-Perceive~\cite{huang2026perceive} predicts camera poses from instructions and visual context. ActiveVLA~\cite{liu2026activevla} selects task-relevant virtual views from 3D observations.

Close-ups may exclude essential reference objects. CLARiM projects the joint ROI into candidate wrist views and ranks them by coverage, projected scale, and motion cost. This geometric heuristic requires neither probabilistic fields nor ray-based information gain estimates. If spatial verification fails in the new image, the agent can reselect instances, rebuild the ROI and replan.

\section{Method}
\label{sec:method}

Fig.~\ref{fig:framework} shows how CLARiM combines combines spatial reasoning, active perception, and closed-loop feedback. The agent selects reference objects and candidate targets from the instruction. A task-driven next-best-view planner uses their joint 3D geometry to frame them together. The agent localizes the target in the wrist image and verifies the specified relations. On failure, it revises the instance set and replans. On success, it reconstructs the target's 3D geometry for grasp planning.

\subsection{Spatial Reasoning for Target Selection}
\label{sec:method-reasoning}

To distinguish visually similar instances, we integrate spatial grounding into task planning. The same referring expression guides active observation and target localization.

\begin{figure}[!t]
\centering
\includegraphics[width=\linewidth]{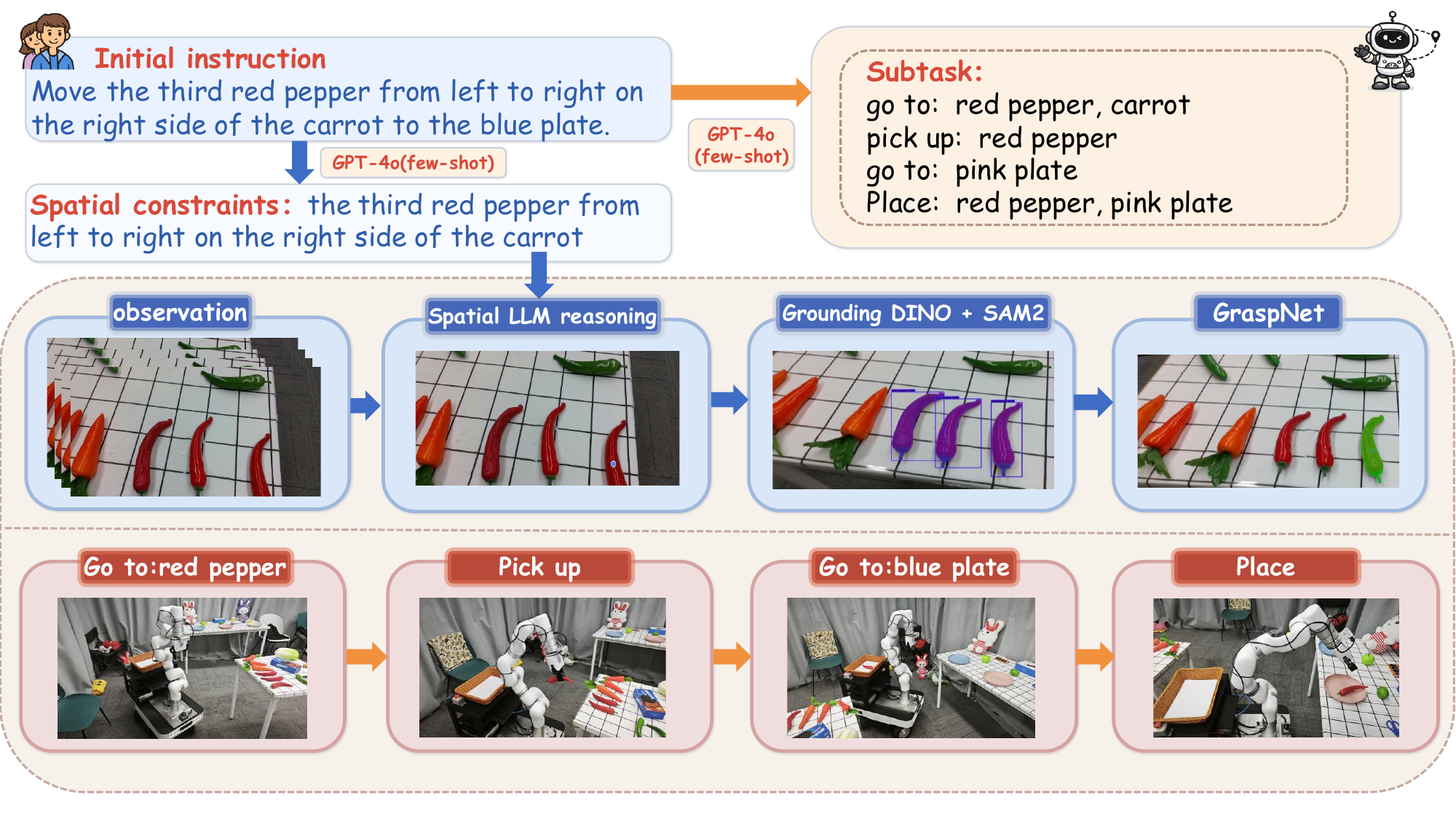}
\caption{Spatial reasoning for language-guided manipulation. The task planner decomposes the instruction into executable subtasks while preserving the spatial referring expression associated with the pickup action. The spatial reasoning agent uses this expression to guide instance selection and target localization.}
\label{fig:spatial-agent}
\end{figure}
\emph{Instruction decomposition.}
The planner decomposes each instruction into executable subtasks and retains the full referring expression $q$ for each pickup. In the example shown in Fig.~\ref{fig:spatial-agent}, the robot uses the carrot as a reference to identify the third red pepper to its right, while the blue plate specifies the destination.

\emph{Local scene representation.}
After navigation, the robot captures ten preset RGB-D wrist views with its base fixed. Grounding DINO and SAM~2 provide detections and masks~\cite{liu2024grounding,ravi2025sam}. We match detections across views using geometry and CLIP features~\cite{radford2021learning}. The local scene graph stores each instance's persistent ID $i$, category, centroid, 3D bounding box, detection confidence, and observed point cloud $P_i$. All geometry is in the robot base frame.

\emph{Instance selection and spatial grounding.}
From $q$, the agent extracts categories and minimum counts. At round $t$, it proposes a set of instance IDs $H_t$ from the graph for joint observation. Here, $H_t$ must include a carrot and at least three red peppers. The agent then verifies the peppers' relative positions and order in the wrist image.

The agent grounds $q$ to a target point in normalized image coordinates or returns an empty prediction if evidence is insufficient. GPT-5 mini~\cite{openaigpt5mini} plans tasks. GPT-6 Astra~\cite{openaiastra} proposes instances, grounds expressions, and verifies spatial relations.

\subsection{Task-Driven Next-Best-View Planning}
\label{sec:method-nbv}

\begin{figure}[!t]
\centering
\includegraphics[width=\columnwidth]{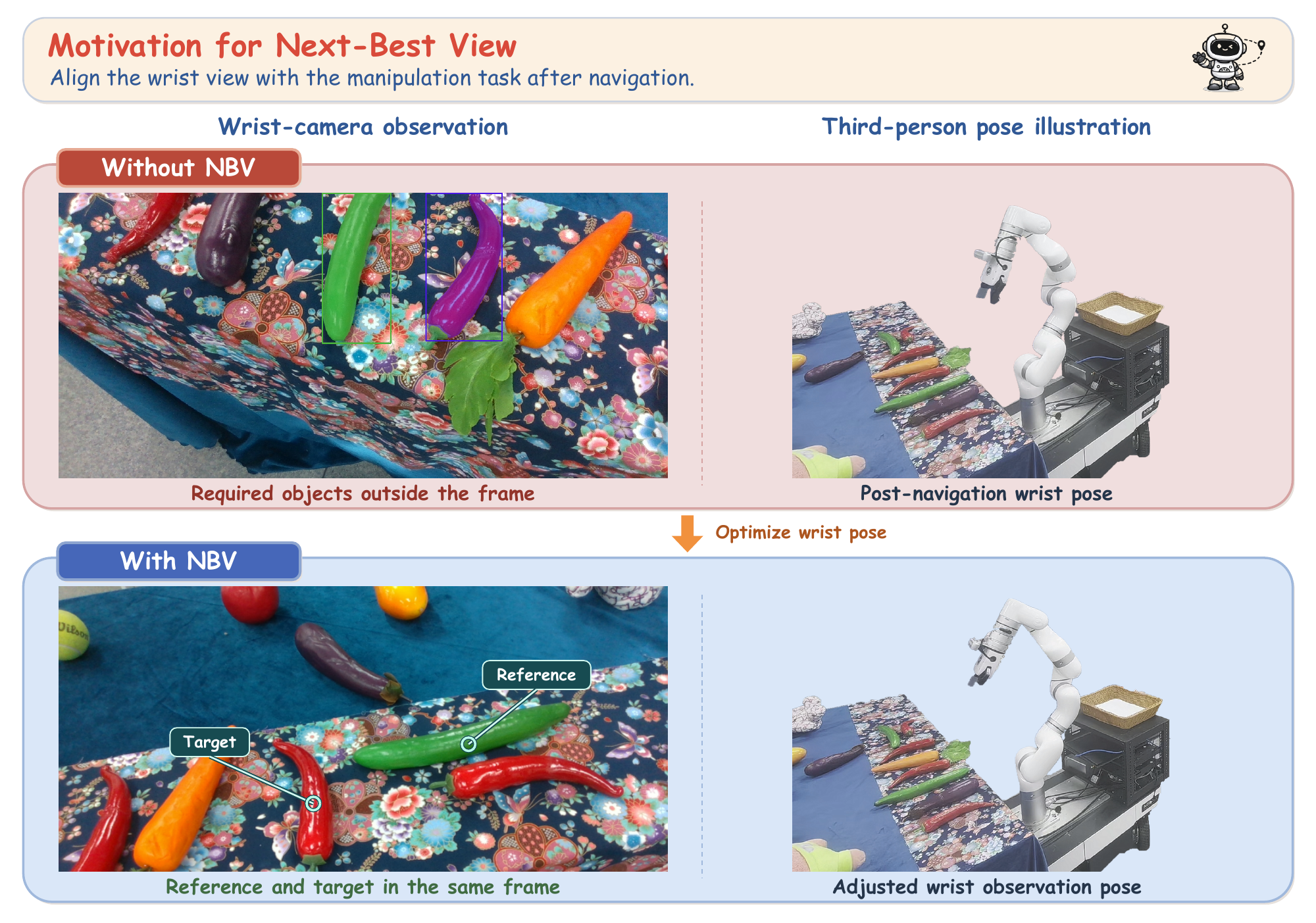}
\caption{Wrist observations before and after viewpoint adjustment. The selected viewpoint brings the reference object and candidate target into the same field of view, providing the visual context required for spatial reasoning.}
\label{fig:nbv-motivation}
\end{figure}

\begin{figure*}[t]
\centering
\includegraphics[width=0.85\textwidth]{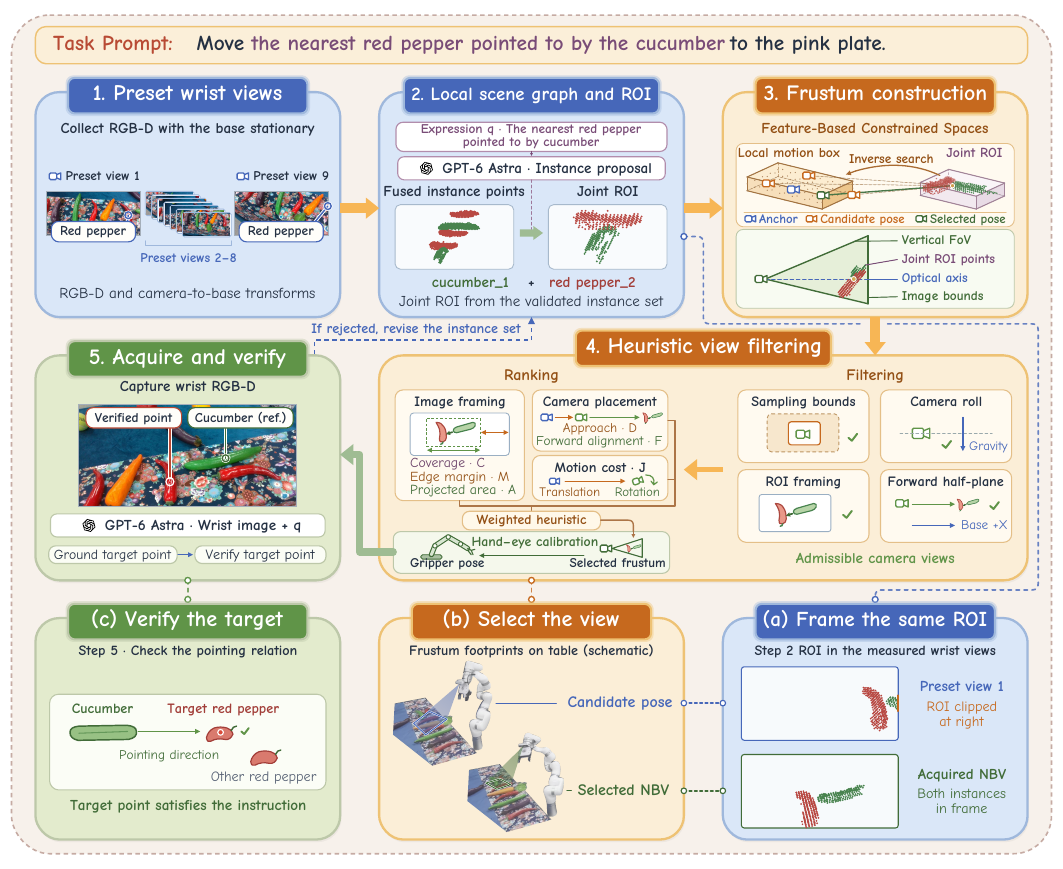}
\caption{Task-driven NBV planning for the instruction \emph{``Move the nearest red pepper pointed to by the cucumber to the pink plate.''} The planner constructs a joint ROI from the selected instances, generates candidate camera frusta, evaluates their projected coverage, and converts the selected camera pose into an end-effector observation pose. The lower panels illustrate (a) the projected ROI before and after viewpoint adjustment, (b) the footprints of candidate and selected camera frusta on the tabletop, and (c) verification of the pointing relation in the acquired image.}
\label{fig:original-nbv}
\end{figure*}

As shown in Fig.~\ref{fig:nbv-motivation}, a close view may reveal how to grasp a pepper but leave the reference object out of frame. We therefore plan for joint visibility before grasp pose estimation, as illustrated in Fig.~\ref{fig:original-nbv}.

\emph{Joint region of interest.}
For a valid set $H_t$ shown in (Section~\ref{sec:method-feedback}), we define the joint ROI as the union of the selected point clouds,
\begin{equation}
    \mathcal{R}_t = \bigcup_{i\in H_t} P_i .
    \label{eq:method_roi}
\end{equation}
Changing references or candidates can alter the extent of $\mathcal{R}_t$ and thus the desired camera pose even within one target category.

Yan et al.~\cite{yan2023active} estimate information gain for active reconstruction by sampling entropy along camera rays in an occupancy probability field. Our initial RGB-D views provide sufficient geometry to evaluate framing online. After each instance revision, we project point clouds directly, avoiding field construction and ray-based information gain estimation.

\emph{Candidate viewpoint generation.}
With the base fixed, we sample camera positions within the arm's reachable workspace on a $5\times7\times3$ grid anchored at the second preset wrist pose. We also include the anchor itself and positions aligned laterally with the ROI if they fall within the grid bounds.
At center $e$, the optical axis points toward the centroid of $\mathcal{R}_t$. We derive the horizontal axis from gravity and choose its sign to match the reference orientation. Given the camera-to-base transform $v={}^bT_c=(R_{bc},e)$, a base-frame point $p$ projects as
\begin{equation}
    p_c=R_{bc}^{\mathsf T}(p-e),\qquad
    u_v(p)=\pi(Kp_c),
    \label{eq:method_projection}
\end{equation}
where $K$ is the intrinsic matrix and $\pi$ denotes perspective division.

Before moving the arm, we evaluate each candidate view by projecting up to 256 points sampled from the ROI, its centroid, and the eight corners of its bounding box. We use coordinate percentiles along each axis to reduce the influence of outliers on the box dimensions. Fig.~\ref{fig:original-nbv}(b) illustrates the tabletop area covered by each candidate view.

\emph{Geometric constraints and heuristic view selection.}
We require the camera to face forward and limit its roll to $\pm15^\circ$. Each candidate view must include the ROI centroid and at least four corners of the bounding box. We give priority to views that capture all sampled points and further narrow the search to the forward $30^\circ$ cone whenever possible.

We rank the remaining views by balancing framing and camera pose against the cost of moving the wrist,
\begin{equation}
    S(v)=S_{\mathrm{frame}}(v)
        +S_{\mathrm{pose}}(v)
        -0.5C_{\mathrm{motion}}(v).
    \label{eq:method_rank}
\end{equation}
\begin{figure}[!t]
\centering
\includegraphics[width=\columnwidth]{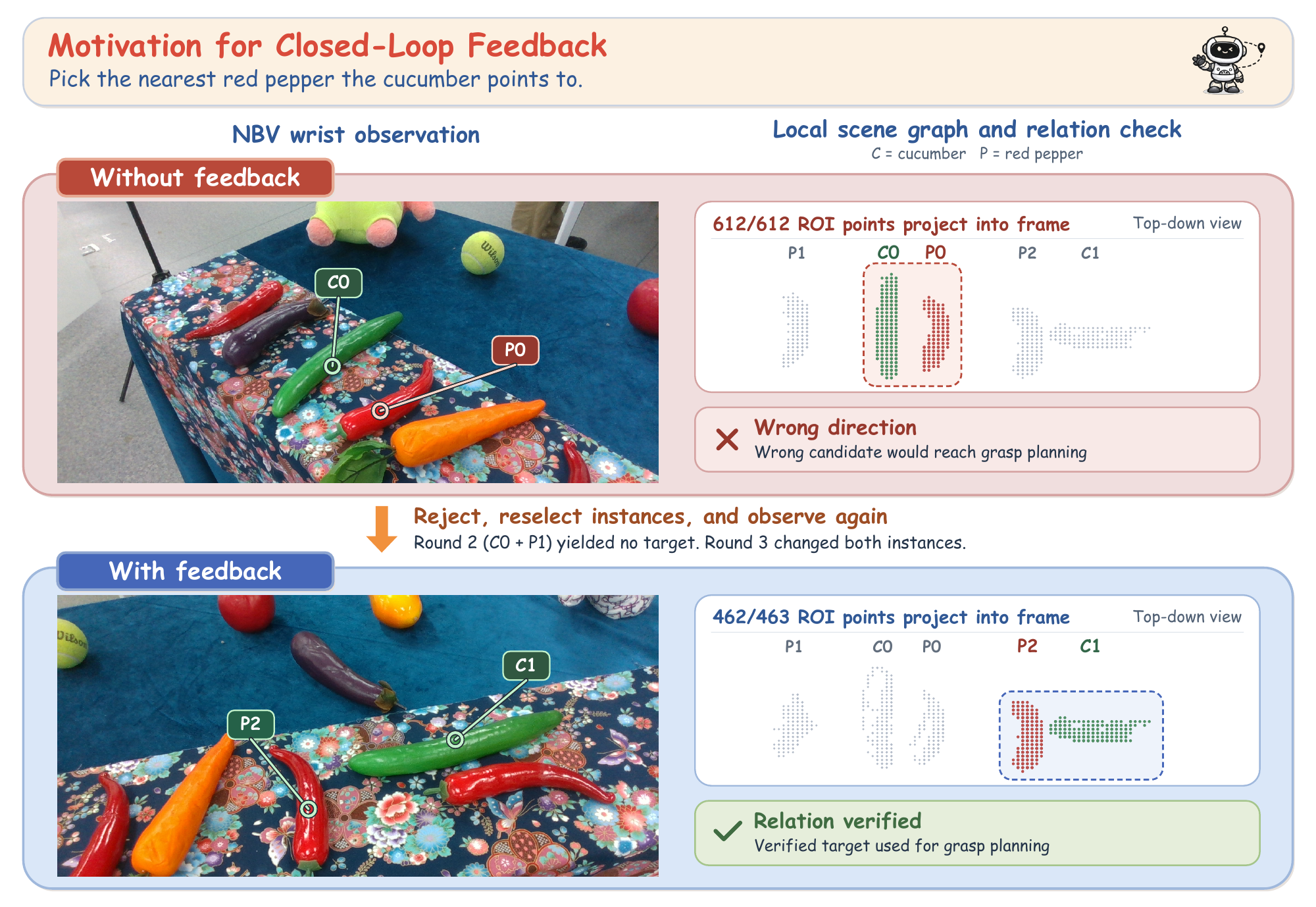}
\caption{Closed-loop verification of a directional spatial relation. Although the initial pair of instances falls within the image boundaries, the predicted target fails the direction check. Revising the instance set and acquiring a new observation yields a target that satisfies the instruction.}
\label{fig:feedback-motivation}
\end{figure}

$S_{\mathrm{frame}}$ favors views that keep the candidates and reference objects together while preserving enough detail to distinguish them. We estimate ROI coverage from the fractions of projected points and box corners inside the image. To prioritize joint visibility, we weight coverage by $3.0$ and the image margin and projected scale by $0.8$ each. 

$S_{\mathrm{pose}}$ favors a closer, more frontal view. We weight the reduction in distance to the ROI by $1.5$ and frontal alignment by $0.75$. 

$C_{\mathrm{motion}}$ penalizes the wrist translation and rotation needed to reach each view. Its weight of $0.5$ limits unnecessary motion when two views offer similar coverage.
 
We use the same scoring function and weights in simulation and on the physical robot.

\emph{End-effector observation pose.}
We select the view $v^\star$ with the highest score. From its camera pose ${}^bT_c^\star$ and the transform ${}^gT_c$ obtained by hand--eye calibration, we compute the end-effector pose
\begin{equation}
    {}^bT_g^\star =
    {}^bT_c^\star({}^gT_c)^{-1}.
    \label{eq:method_gripper}
\end{equation}

The robot captures an RGB-D image at this pose. Because projection alone cannot account for occlusion, the agent verifies the spatial relation in the newly captured image, as shown in Fig.~\ref{fig:original-nbv}(c). Once the target is verified, the controller computes a separate grasp pose from the reconstructed target geometry.

\begin{figure*}[!t]
\centering
\includegraphics[width=0.85\textwidth]{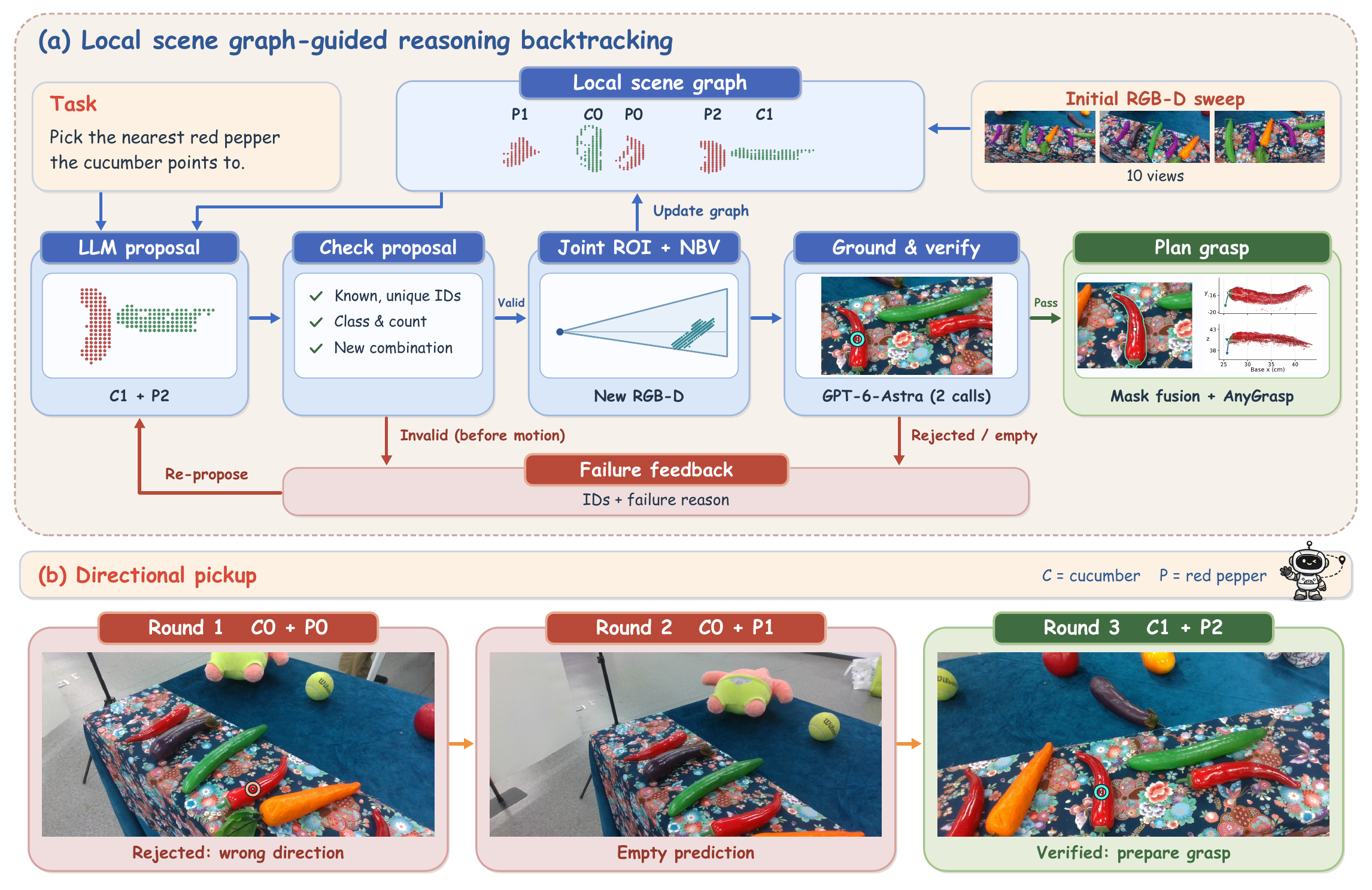}
\caption{Local scene graph-guided closed-loop feedback. (a) Invalid proposals, rejected target points, and empty predictions trigger instance reselection using the updated scene graph and failure history. A verified target point guides mask fusion and grasp planning. (b) The instance combination \texttt{C0 + P0} fails the direction check, \texttt{C0 + P1} yields an empty prediction, and \texttt{C1 + P2} passes verification. C and P denote cucumber and red pepper instances, respectively.}
\label{fig:feedback-policy}
\end{figure*}

\subsection{Closed-Loop Feedback Guided by a Local Scene Graph}
\label{sec:method-feedback}

Even with full coverage, a view of a carrot and three red peppers may show only two to the carrot's right. The count constraint holds, but the third pepper to the right remains unidentified.

Guided by the local scene graph, CLARiM validates the instance set before wrist motion and verifies spatial relations after image acquisition. Fig.~\ref{fig:feedback-motivation} shows how reselection corrects a prediction. Fig.~\ref{fig:feedback-policy} details the loop.

\emph{Local scene graph and reasoning history.}
Ten preset views initialize the graph. At round $t$, $L_t$ maps persistent IDs to categories and observed 3D geometry. The agent proposes nodes $H_t$ for joint observation under $q$.
For each pickup, $\mathcal{H}_{<t}$ stores previous proposals and $\mathcal{F}_{<t}$ records each failure reason and, if available, the predicted point. The agent proposes instances from $(q,L_t,\mathcal{H}_{<t},\mathcal{F}_{<t})$. Persistent IDs link past verification results to objects across geometry updates.

\emph{Instance proposal validation.}
Before wrist motion, the controller checks for valid, distinct IDs and enforces category and minimum count constraints. It rejects repeated combinations regardless of ID order.

The controller checks history before recording each proposal. On rejection, it logs the reason and requests another set without moving the arm. Three failed attempts in one stage trigger a proposal error. A valid set defines the joint ROI. If no view is admissible, the controller returns a planning error.

\emph{Local scene graph update.}
In each new RGB-D view, we match detections one-to-one with same-category instances whose centroids are at most 10\,cm apart. Matched instances retain their IDs as their geometry changes. New instances receive new IDs. Out-of-view instances remain available for reasoning.

\emph{Spatial relation verification and reasoning backtracking.}
GPT-6 Astra predicts a normalized target point from $q$ and the wrist image. A second call to the same model verifies the indicated object against $q$ using the original image and a copy marked with the point. For empty predictions, the controller requests an image-based explanation.

If verification fails or no point is returned, the controller logs the attempted IDs, any predicted point and failure reason in $\mathcal{F}_{<t+1}$. Using the updated graph and failure history, the agent backtracks and revises the candidates, reference object, or both. It rebuilds the ROI, replans the view and repeats verification.

The three-attempt limit applies per proposal stage. Consecutive visual rejections have no fixed limit.

\emph{Target geometry reconstruction and grasp planning.}
The verified point selects a mask of the target category or serves as a segmentation prompt if the match is ambiguous or missing. The verified mask anchors geometric matching across views.
For each associated view $j$, $M_j$, $D_j$, $K_j$, and $(R_j,t_j)$ denote the target mask, depth image, intrinsic matrix, and camera-to-base transform, respectively. Back-projection yields the base-frame target cloud $Q_j$ as
\begin{equation}
    \begin{aligned}
    Q_j=\big\{&
    R_j[D_j(u)K_j^{-1}\tilde{u}]+t_j
    \;\big|\;\\
    &u\in M_j,\ D_j(u)\text{ is valid}
    \big\},
    \end{aligned}
    \label{eq:targetbackprojection}
\end{equation}
where $\tilde{u}$ denotes the homogeneous coordinates of pixel $u$. We fuse only instances passing a bidirectional 3D overlap test against the anchor geometry.
AnyGrasp~\cite{fang2023anygrasp} generates six-degree-of-freedom grasp candidates from the fused point cloud. We check their projected centers against the verified mask. The controller selects a grasp by translation and rotation costs, with a geometric fallback when needed.

\begin{figure}[tbp]
\centering
\includegraphics[trim=12bp 12bp 35bp 3bp,clip,width=\linewidth]{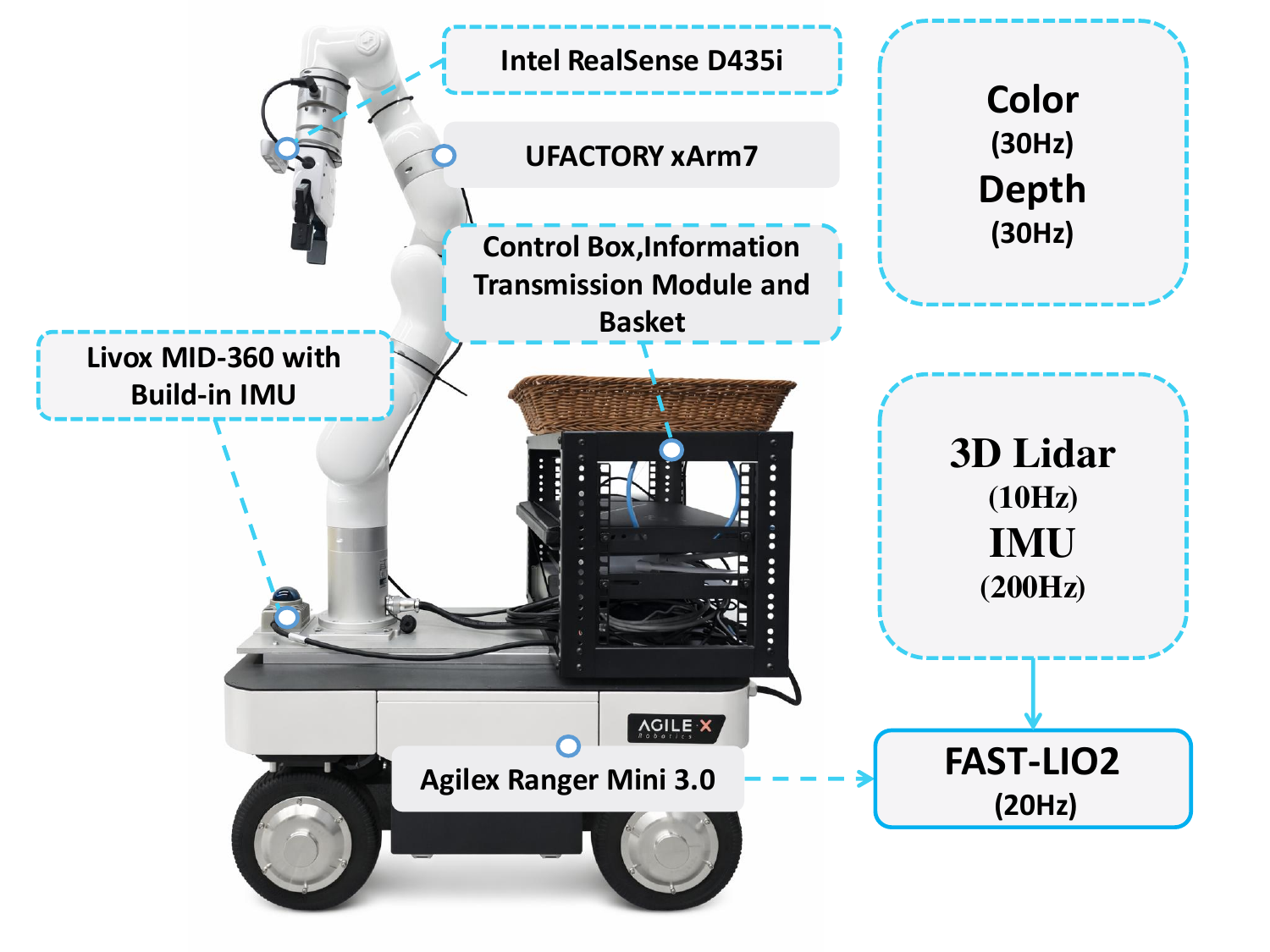}
\caption{The AgileX RANGER MINI~3.0 carries a UFACTORY xArm7 with an Intel RealSense D435i at the wrist. The rear basket supports transport between workspaces. Sensor and localization rates are shown at right.}
\label{fig:platform}
\end{figure}
\section{Experiments}
\label{sec:experiments}

We compare CLARiM and DovSG on target localization and pick-and-place success in real and simulated environments. Ablations assess how spatial referring, NBV planning and closed-loop feedback affect target selection and grasping.

\begin{figure}
    \centering
    \includegraphics[width=\linewidth]{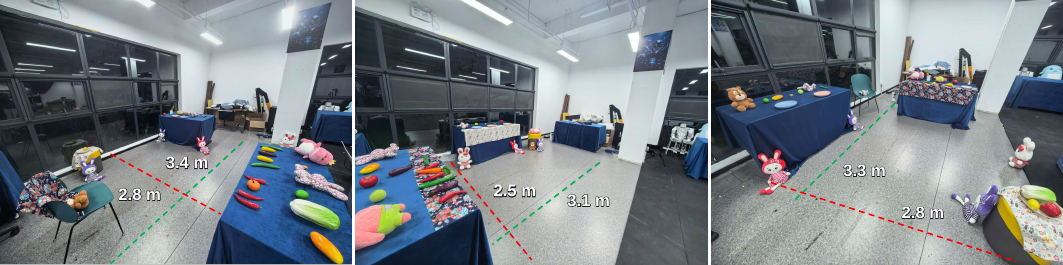}
    \caption{experiment scenes}
    \label{fig:experimental_scenes}
\end{figure}
\subsection{Experimental Setup}

\textbf{Robot system setup.}
As shown in Fig.~\ref{fig:platform}, the xArm7 carries a two-finger parallel gripper and a wrist-mounted D435i capturing RGB-D at 30\,Hz. FAST-LIO2~\cite{xu2022fast} uses 10\,Hz lidar and 200\,Hz inertial data from a Livox MID-360 for localization.

\textbf{Computing platform.}
The onboard laptop, equipped with an Intel Core i9-14900HX and an NVIDIA RTX~4090 Laptop GPU, runs ROS~2 for real-time navigation, localization, arm control and synchronized sensing. The remote workstation uses an Intel Core Ultra~7~265K and an NVIDIA RTX~4060~Ti for spatial LLM planning, open-vocabulary perception, sensor processing and real-time construction and updates of the dynamic 3D scene graph.

\textbf{Experiment scenes.}
Across the three indoor scenes shown in Fig.~\ref{fig:experimental_scenes}, we varied the poses of targets, reference objects and same-category distractors to test spatial reasoning. RGB images provide spatial cues, while depth enables target point cloud reconstruction for grasp planning.

\textbf{Simulation environment.}
We modeled our robot in OmniGibson 3.9.3 on NVIDIA Isaac Sim 5.1.0~\cite{nvidia2025isaacsim} and built three indoor scenes using assets of BEHAVIOR-1K~\cite{li2023behavior}. We varied same-category objects and their relative positions to test spatial reasoning. Both settings share the same pipeline, with the workstation and robot server exchanging sensor data and commands for navigation, observation, grasping, transport and placement.

\subsection{Tasks and Metrics}

\textbf{Task setup.}
Both systems execute four types of real-world pick-and-place instructions specifying a target and destination in natural language.

\begin{enumerate}
  \item \textbf{Basic instructions.} Category alone identifies the target without similar distractors.
  \item \textbf{Complex spatial instructions.} Direction, distance, or order relative to reference objects distinguishes similar instances.
  \item \textbf{Complex spatial instructions with incomplete initial views.} Targets and references may be partially visible, absent, or observed separately. Wrist repositioning enables joint observation to resolve the relation.
  \item \textbf{Incomplete initial views with several candidate regions.} Beyond Type~3, multiple object groups satisfy the category constraints. The robot must select a candidate region of interest before viewpoint planning.
\end{enumerate}

\textbf{Quantitative metrics.} Task success rate (TSR) measures whether the robot picks up and places the target as instructed. Grounding accuracy (GA) is the percentage of trials in which the predicted point lies within the annotated target mask. ROI-F1 is the average F1 score between the selected and annotated sets of relevant objects. Joint visibility rate (JVR) measures whether the final view is sufficient to resolve the specified spatial relation. The mean number of extra views per trial (MEV) excludes initial observations.

\textbf{Ablation metrics.} Since trials end after the grasp attempt, we retain GA and replace TSR with grasp success rate (GSR) for the target object. For configurations with feedback, we compute mean feedback retries per trial (MFR) over all trials, including those with no retries.

\textbf{Simulation metrics.} We report GA, GSR, TSR and MEV. For DovSG, GA is based on the object selected for grasping. GSR requires lifting the target object. We also report the average time from the first local observation to grasp pose generation, considering only paired trials in which both methods produce valid grasp poses.

\subsection{Quantitative Experiments}

\begin{table*}[t]
  \centering
  \caption{Experiment results on the physical robot system.}
  \label{tab:pick-place}
  \vspace{1pt}
  \footnotesize
  \setlength{\tabcolsep}{1.5pt}
  \renewcommand{\arraystretch}{1.06}
  \begin{tabular*}{\textwidth}{@{\extracolsep{\fill}}l*{10}{c}@{}}
    \toprule
    \textbf{Type}
      & \multicolumn{2}{c}{\textbf{TSR}~\(\uparrow\)}
      & \multicolumn{2}{c}{\textbf{GA}~\(\uparrow\)}
      & \multicolumn{2}{c}{\textbf{ROI-F1}~\(\uparrow\)}
      & \multicolumn{2}{c}{\textbf{JVR}~\(\uparrow\)}
      & \multicolumn{2}{c}{\textbf{MEV}~\(\downarrow\)} \\
    \cmidrule(l{2pt}r{2pt}){2-3}\cmidrule(l{2pt}r{2pt}){4-5}\cmidrule(l{2pt}r{2pt}){6-7}
    \cmidrule(l{2pt}r{2pt}){8-9}\cmidrule(l{2pt}r{2pt}){10-11}
    & DovSG & Ours & DovSG & Ours & DovSG & Ours & DovSG & Ours & DovSG & Ours \\
    \midrule
    Type 1
      & 11/16~(68.75\%) & 12/16~(75.00\%)
      & 13/16~(81.25\%) & 15/16~(93.75\%)
      & \textemdash & 14/16~(87.50\%)
      & \textemdash & 16/16~(100.00\%)
      & \textemdash & 1.00 \\
    Type 2
      & 8/15~(53.33\%) & 12/15~(80.00\%)
      & 10/15~(66.67\%) & 15/15~(100.00\%)
      & \textemdash & 13/15~(86.67\%)
      & \textemdash & 15/15~(100.00\%)
      & \textemdash & 1.00 \\
    Type 3
      & 9/25~(36.00\%) & 17/25~(68.00\%)
      & 12/25~(48.00\%) & 23/25~(92.00\%)
      & \textemdash & 20.67/25~(82.68\%)
      & \textemdash & 24/25~(96.00\%)
      & \textemdash & 1.04 \\
    Type 4
      & 11/38~(28.95\%) & 24/38~(63.16\%)
      & 14/38~(36.84\%) & 30/38~(78.95\%)
      & \textemdash & 29/38~(76.32\%)
      & \textemdash & 33/38~(86.84\%)
      & \textemdash & 2.16 \\
    \midrule
    \textbf{Overall}
      & \textbf{39/94~(41.49\%)} & \textbf{65/94~(69.15\%)}
      & \textbf{49/94~(52.13\%)} & \textbf{83/94~(88.30\%)}
      & \textemdash & \textbf{76.67/94~(81.56\%)}
      & \textemdash & \textbf{88/94~(93.62\%)}
      & \textemdash & \textbf{1.48} \\
    \bottomrule
  \end{tabular*}
\end{table*}

Across 94 real-world trials, CLARiM achieved 88.30\% GA and 69.15\% TSR. As shown in Table~\ref{tab:pick-place}, these rates respectively exceeded those of DovSG by 36.17 and 27.66 percentage points.

CLARiM's final view included all required objects in every Type~1 and Type~2 trial. In Type~1, only one object matched the requested category. Although the target was visible in all 16 trials, CLARiM located it correctly in 15. A poor camera angle after navigation may have made it harder for SAM~2 to separate the target from the background.

In Type~2, with same-category distractors, DovSG's GA dropped from 81.25\% (Type~1) to 66.67\%, whereas CLARiM succeeded in all 15 trials. Spatial referring likely helped the robot distinguish similar objects by their relative positions. The robot completed 12 of the 15 tasks, so all three failures occurred after successful grounding.

The largest gain in GA occurred in Type~3, where the initial views were incomplete. CLARiM achieved a grounding accuracy of 92.00\%, compared with 48.00\% for DovSG. With an average of 1.04 additional views per trial, CLARiM reached a JVR of 96.00\%. ROI-guided NBV planning likely helped by framing candidate targets and reference objects together for relative-position comparison.

In Type~4, which required choosing among multiple candidate regions, CLARiM's JVR declined from 96.00\% to 86.84\% as extra views rose from 1.04 to 2.16. When the observed spatial relations did not match the instruction, closed-loop feedback allowed the robot to reconsider its initial choice and inspect another region. CLARiM completed 24 of 38 tasks, compared with 11 for DovSG. The TSR advantage over DovSG grew from 6.25 percentage points in Type~1 to 34.21 in Type~4, the largest gain across all four task types.

\subsection{Ablation Study}

\begin{table}[t]
  \centering
  \caption{Ablation study on grasping with spatial instructions.}
  \label{tab:ablation}
  \footnotesize
  \setlength{\tabcolsep}{1.9pt}
  \renewcommand{\arraystretch}{1.06}
  \resizebox{\columnwidth}{!}{%
    \begin{tabular}{@{}lcccccc@{}}
      \toprule
      \textbf{Configuration}
        & \textbf{Spatial Referring}
        & \textbf{NBV}
        & \textbf{Feedback}
        & \textbf{GA}~$\uparrow$
        & \textbf{GSR}~$\uparrow$
        & \textbf{MFR}~$\downarrow$ \\
      \midrule
      Base DovSG
        & -- & -- & --
        & 17/27~(62.96\%)
        & 15/27~(55.56\%)
        & --- \\
      Spatial only
        & $\checkmark$ & -- & --
        & 18/27~(66.67\%)
        & 17/27~(62.96\%)
        & --- \\
      NBV only
        & -- & $\checkmark$ & --
        & 12/27~(44.44\%)
        & 11/27~(40.74\%)
        & --- \\
      \midrule
      w/o Spatial
        & -- & $\checkmark$ & $\checkmark$
        & 15/27~(55.56\%)
        & 13/27~(48.15\%)
        & 0.15 \\
      w/o NBV
        & $\checkmark$ & -- & $\checkmark$
        & \textbf{22/27~(81.48\%)}
        & 19/27~(70.37\%)
        & 0.59 \\
      w/o Feedback
        & $\checkmark$ & $\checkmark$ & --
        & 21/27~(77.78\%)
        & 17/27~(62.96\%)
        & --- \\
      \midrule
      \textbf{Full model}
        & $\checkmark$ & $\checkmark$ & $\checkmark$
        & \textbf{22/27~(81.48\%)}
        & \textbf{20/27~(74.07\%)}
        & 0.19 \\
      \bottomrule
    \end{tabular}%
  }
\end{table}

As Table~\ref{tab:ablation} shows, CLARiM grasped the intended object in 20 of 27 trials, compared with 15 for DovSG. Removing spatial referring caused the largest drop in performance. GA fell from 81.48\% to 55.56\%, and GSR from 74.07\% to 48.15\%. With NBV alone, GSR was 40.74\%. Without spatial cues, even a clearer view can lead the robot to grasp the wrong object.

Adding NBV to spatial referring increased the number of trials with correct grounding from 18 to 21, but successful grasps remained at 17. Adding feedback raised these counts to 22 and 20, respectively. Feedback allowed the robot to revise its choice before grasping if the observed spatial relation did not match the instruction.

With feedback enabled, NBV mainly reduced retries. Grounding was correct in 22 of 27 trials with or without NBV. Adding NBV reduced MFR from 0.59 to 0.19 and increased successful grasps from 19 to 20. Seeing the target and its reference objects together may have made the spatial relation easier to verify.

\subsection{Simulation Experiments}
\label{sec:clarim-sim}

\begin{table}[t]
  \centering
  \caption{Simulation results under fixed and perturbed layouts.}
  \label{tab:clarim-sim-results}
  \footnotesize
  \setlength{\tabcolsep}{1.65pt}
  \renewcommand{\arraystretch}{1.20}
  \resizebox{\columnwidth}{!}{%
  \begin{tabular}{@{}llccccc@{}}
    \toprule
    \textbf{Layout} & \textbf{Method}
    & \textbf{GA}~\(\uparrow\)
    & \textbf{GSR}~\(\uparrow\)
    & \textbf{TSR}~\(\uparrow\)
    & \textbf{MEV}~\(\downarrow\)
    & \textbf{Time (s)}~\(\downarrow\) \\
    \midrule
    Fixed
    & DovSG
    & 30/72 (41.7\%)
    & 19/72 (26.4\%)
    & 15/72 (20.8\%)
    & \textemdash
    & \textbf{220.35} \\
    & CLARiM
    & \textbf{71/72 (98.6\%)}
    & \textbf{52/72 (72.2\%)}
    & \textbf{43/72 (59.7\%)}
    & 1.06
    & 237.66 \\
    \midrule
    Perturbed
    & DovSG
    & 27/72 (37.5\%)
    & 10/72 (13.9\%)
    & 8/72 (11.1\%)
    & \textemdash
    & \textbf{214.46} \\
    & CLARiM
    & \textbf{70/72 (97.2\%)}
    & \textbf{48/72 (66.7\%)}
    & \textbf{38/72 (52.8\%)}
    & 1.13
    & 237.67 \\
    \midrule
    Overall
    & DovSG
    & 57/144 (39.6\%)
    & 29/144 (20.1\%)
    & 23/144 (16.0\%)
    & \textemdash
    & \textbf{217.49} \\
    & CLARiM
    & \textbf{141/144 (97.9\%)}
    & \textbf{100/144 (69.4\%)}
    & \textbf{81/144 (56.3\%)}
    & 1.09
    & 237.67 \\
    \bottomrule
  \end{tabular}%
  }
\end{table}

In 144 paired trials across three scenes, the robot had to distinguish objects of the same category by their relative positions. In half of the trials, we introduced small random variations in object positions and orientations. Both layouts shared the same global scene memory, with the robot acquiring local RGB-D observations during execution.

As shown in Table~\ref{tab:clarim-sim-results}, CLARiM achieved a grounding accuracy of 98.6\% under the fixed layout, compared with 41.7\% for DovSG. This improvement may be mainly attributed to spatial referring, which distinguishes objects of the same category by their relative positions. CLARiM also improved Pick SR and TSR by 45.8 and 38.9 percentage points, respectively, with only a 7.9\% increase in grasp pose generation time.

GA and GSR dropped less for CLARiM than for DovSG under the same perturbations. In particular, GSR fell by 5.6 percentage points for CLARiM and 12.5 for DovSG. ROI-guided NBV planning and closed-loop feedback may have helped the robot adjust its grasp planning to changes and correct target selection errors. MEV rose slightly from 1.06 to 1.13, while grasp pose generation time remained nearly unchanged. CLARiM's advantage in TSR grew to 41.7 percentage points. In both settings, the drop from GA to Pick SR suggests that grasping remains a challenge even after accurate localization.

\section{Conclusion}
\label{sec:conclusion}

CLARiM grounds complex spatial instructions in mobile manipulation by jointly observing candidate targets and reference objects. Closed-loop feedback guided by a local scene graph corrects instance selection errors. In real-world trials, CLARiM achieved 88.30\% GA and 69.15\% TSR, outperforming DovSG by 36.17 and 27.66 percentage points, respectively. Ablations highlight the complementary roles of spatial reasoning, active perception, and feedback in target selection and grasping. ROI selection remains ambiguous when multiple instance combinations satisfy category and count constraints. Future work will explore relation-aware viewpoint planning to reduce redundant observations and improve manipulation reliability in ambiguous scenes.

\bibliographystyle{IEEEtran}
\bibliography{references/references}
\end{document}